\documentclass[final,5p,times,authoryear]{elsarticle}

\usepackage{framed,multirow}

\usepackage{amssymb}
\usepackage{latexsym}

\usepackage{url}
\usepackage{float}
\usepackage{placeins}
\usepackage{xcolor}
\usepackage{makecell}
\usepackage{tabu, booktabs}
\usepackage{hyperref}
\usepackage{lineno}
\usepackage{bigstrut}
\usepackage{enumitem}
\definecolor{newcolor}{rgb}{.8,.349,.1}
\usepackage{colortbl}
\usepackage[table]{xcolor}
\usepackage{subcaption}
\usepackage{comment}

\usepackage{enumitem}
\usepackage{amsmath}
\usepackage{amsmath}
\usepackage{booktabs}   % for professional tables
\usepackage{fp}         % for floating point arithmetic
\usepackage{tabularx}
\usepackage{multirow}
\usepackage{makecell}
\usepackage{cleveref}
\crefname{figure}{Fig.}{Figs.}
\Crefname{figure}{Fig.}{Figs.}
\usepackage{float}
\usepackage{tikz}

\definecolor{academicgreen}{RGB}{20,170,20}

\newcommand{\improveNumSize}{\huge}   % 数值大小
\newcommand{\improveDiffSize}{\Large}  % 箭头和差值大小

\newcommand{\improve}[2]{%
  \FPeval{\diff}{round(#2-#1:2)}%
  \ifdim \diff pt > 0pt
    \shortstack{%
      {\improveNumSize #2}\\%
      {\textcolor{academicgreen}{\improveDiffSize (↑\diff)}}%
    }%
  \else
    \FPeval{\absdiff}{round(abs(#2-#1):2)}%
    \shortstack{%
      {\improveNumSize #2}\\%
      {\textcolor{red}{\improveDiffSize (↓\absdiff)}}%
    }%
  \fi
}

\newcommand{\improveStd}[3]{%
  \FPeval{\diff}{round(#2-#1:2)}%
  \ifdim \diff pt > 0pt

      {\improveNumSize #2 $\pm$ #3} {\textcolor{academicgreen}{\improveDiffSize (↑\diff)}}

  \else
    \FPeval{\absdiff}{round(abs(#2-#1):2)}%
    \shortstack{%
      {\textcolor{red}{\improveDiffSize (↓\absdiff)}}\\%
      {\improveNumSize #2 $\pm$ #3}%
    }%
  \fi
}

\definecolor{newcolor}{rgb}{.8,.349,.1}


\begin{document}

% \verso{Huamin Wang and \textit{et~al.}}

\begin{frontmatter}

\title{MICS-Bench: A Benchmark of Foundation Models for Medical In-Context Segmentation}

\author[1,2]{Huamin Wang}
\author[2]{Rongzhao Zhang}
\author[2]{Jie Xu}
\author[3]{Hanyu Jiang}
\author[4]{Wenjun Liao}
\author[4]{Shichuan Zhang}
\author[1,2]{Shaoting Zhang}
% \author[3]{Wenjun Liao\corref{cores}}\ead{lwjpsy@163.com}
\author[1,2]{Guotai Wang\corref{cores}}\ead{guotai.wang@uestc.edu.cn}

\cortext[cores]{Corresponding author.}

\address[1]{School of Mechanical and Electrical Engineering, University of Electronic Science and Technology of China, Chengdu, China.}
\address[2]{Shanghai Artificial Intelligence Laboratory, Shanghai, China.}
\address[3]{Department of Radiology, Functional and Molecular Imaging Key Laboratory of Sichuan Province, West China Hospital, Sichuan University, Chengdu, China}
\address[4]{Department of Radiation Oncology, Sichuan Cancer Center, Radiation Oncology Key Laboratory of Sichuan Province, Sichuan Clinical Research Center for Cancer, Sichuan Cancer Hospital and Institute, University of Electronic Science and Technology of China, Chengdu, China.}
% \address[5]{Qing Yuan Research Institute, Shanghai Jiao Tong University, Shanghai, China}

\begin{abstract}
In-Context Learning (ICL) enables foundation models to adapt to new tasks without parameter updates, yet their capability for medical image segmentation remains underexplored. This work presents MICS-Bench, a comprehensive benchmark and systematic analysis of foundation models for training-free medical in-context segmentation. Using a unified prototype-based support-query framework with frozen visual encoders, we evaluate 19 general-domain, medical-specific, and multimodal models across nine imaging modalities with 38 targets. 
Experimental results show that ICL ability varies substantially across target structures and model families, with SAM3 achieving the overall best performance, and its in-context segmentation outperforms text-prompted segmentation models in dealing with unseen classes. In addition, medical-specific foundation models had an advantage on some radiological modalities, but did not provide universal advantages over general-domain models. We also found that support-side perturbations could induce large performance changes, indicating that the robustness of foundation models in medical ICL should be improved.  
The promising results and performance variance in our benchmark helps a better understanding of current capabilities, limitations, and potential future directions in developing and leveraging foundation models for training-free medical in-context segmentation.
Source code will be released at: \url{https://github.com/hilab-git/MICS-Bench}.
\end{abstract}


\end{frontmatter}
\raggedbottom
\clubpenalty=10000
\widowpenalty=10000
\displaywidowpenalty=10000

%% main text
\section{Introduction}
\label{sec:introduction}
Foundation Models (FMs)~\citep{fm_survey_tpami2025} have fundamentally transformed the computer vision field by learning generalizable representations from large-scale, heterogeneous data, enabling effective transfer and adaptation to diverse downstream tasks~\citep{metalearn_tpami2021}. Beyond the feature transferability, a distinctive property of FMs is their  capacity to generalize to novel, unseen tasks without explicit supervision, typically manifested through In-Context Learning (ICL)~\citep{llmfss_nips2020,reliablefm_tmlr2025}, which is also known as one (or few) shot learning, where the models conduct inference on a new test (query) image by refering to one or few annotated support images without parameter update. This paradigm enables rapid task adaptation during inference~\citep{fssm_arxiv2024}, which is important for demonstrating the models' ability to have robust  feature  representation with generalizability to new tasks and senarios rather than mere superficial memorization of its training distribution~\citep{fmgen_eccv2024}. 

For medical image segmentation, the ICL ability of models is especially important due to the high time cost and human efforts required for large-scale annotations. In addition, considering the various imaging modalities and different target tissues, traditioinal close-set segmentation models trained with parts of these modalities and tissues cannot deal with previous unseen image modalities and segmentation targets. Therefore, ICL is appealing as it supports open-set segmentation, i.e., dealing with previously unseen image modalities and targets under the guidance of one or few examples as the support.  

For ICL in mediacl image segmentation, previous works mainly focused on the architecture design and pretraining paradigm. For architecture design, a typical model~\citep{Amirreza2018} consists of a conditioning branch to deal with the support image, a segmentation branch to deal with the query image, and a set of interaction blocks that convey the information from the support image to the query. For example, \cite{roy2020squeeze} introduced lightweight `squeeze \& excite’ blocks to connect the two branches. In addition, some prototype-based methods~\citep{Dong2018,WANG2026108918} typically compare prototypes extracted  from support images with
query features for segmentation. However, most of these methods used the same dataset, such as abdominal Computed Tomography (CT) scans, for training and testing~\citep{roy2020squeeze}, where the test categories may appear as background in the training set, causing these categories to not be compeletely ``unseen''~\citep{WANG2026108918}. In addition, due to the requirement for annotated training images, the training set of these methods only contain a single modality such as CT, limiting the model's generalizability to other modalities. To deal with this problem, some self-supervised methods have been proposed for ICL~\citep{ouyang2022alpnet}, so that unlabeled training set at a larger scale can be leveraged to enhance the generalizability. For instance, ALPNet~\citep{ouyang2022alpnet} constructs superpixel-based pseudo-tasks for annotation-free pre-training, enabling one-shot medical image segmentation with previously unseen modalities. 

The idea of large-scale pretraining has further led to the emergence of foundation models~\citep{oquab2024dinov2,sam_iccv2023}. Therefore, more recent works have tried to apply FMs to ICL-based medical image segmentation. For example, \cite{ProtoSAM} used pre-trained DINOv2~\citep{oquab2024dinov2} encoders in the conditional  and segmentation branches,  and used  adaptive local prototype pooling to obtain the segmentation output in the query image. Similarly, Matcher~\citep{liu2023matcher} uses the pretrained encoder of a vision FM to extract features for both the support and query, and then calculates patch-wise similarity between the two features for label propagation, which obtains a coarse segmentation that derives prompts for the Segment Anything Model (SAM)~\citep{sam_iccv2023} for refinement. Such new paradigms avoid using domain-specific images for training, and demonstrate the feasibility of employing off-the-shelf vision FMs for ICL-based image segmentation. 

Despite the promising trend, there have been insufficient studies on FM-based training-free ICL for medical image segmentation, and there are still several critical questions that need to be answered. Firstly, due to the difference in pretraining images' scale, diversity, modality, and learning paradigm, it remains unclear how the ICL ability of different vision foundation models varies when applied to medical image segmentation. Secondly, considering the 
various imaging modalities, scanning devices and prototcols, together with the complexity of size and shape distributions of tissues and lesions, it is uncelar to what degree the foundation models are generalizable to in-context segmentation in the medical domain with heterogeneous image styles and contents.  
Thirdly, in addition to general vision FMs, some medical specific FMs have also been proposed~\citep{medsam_nc2024,biomedclip2025}, and it is unclear how FMs pre-trained with medical images can beat their general counterparts when applied to ICL-based medical image segmentation. Lastly,  as segmentation output of the query image depends on the labeled support image, it remains unclear how robust the FMs are to different supports and  disturbations (e.g., corruption and style change) applied to the support image. 

To answer these questions for a comprehensive understanding of the recent FMs' ability for ICL-based medical image segmentation, we introduce the MICS Benchmark, a unified  framework for evaluating the performance of vision FMs in training-free Medical In-Context Segmentation. Although there have been several benchmarks for evaluating the performance of FMs in medical image segmentation, they mainly focus on some specific FMs such as SAM~\citep{huang2024samMIA} and DINOV3~\citep{dinov3bench2025}, or on a specific dataset such as that for abdominal organ segmentation~\citep{Aeval_MIA2025}. Some other benchmarks have a borader coverage of FM types and medical imaging modalities, but they mainly focus on classification tasks~\citep{scidata2023fm_cls} and few-shot fine-tuning~\citep{cbms2025_fm_tumor_seg_ben} that require downstream training with model update. To the best of our knowledge, this work is the first benchmark of vision foundation models for medical in-context segmentation, where the training-free setting can better evalute foundation models' insintric genralizability to medial image segmentation tasks than fine-tuning-based evaluation. The contributions of this work are summarized as follows:

\begin{enumerate}[label=\arabic*)]
\item We curated a benchmark for fair, training-free evaluation of foundation models for medical in-context segmentation, covering 19 foundation models across 9 medical imaging modalities with 38 segmentation targets.
\item We built a unified prototype-based dense matching  framework that is general to different types of foundation models for training-free in context learning for diverse medical image segmentation tasks.
\item In addition to comparing the general in-context segmentation performance of foundation models, we also investiated the advantage of in-context segmentation over text-prompted segmentation models in dealing with new targets, and analyzed their sensitivity to perturbations on support images, providing a comprehensive evaluation and practical guidance for medical in-context segmentation.
\end{enumerate}

\begin{figure*}[!ht] 
    \centering 
    \includegraphics[width=\textwidth]{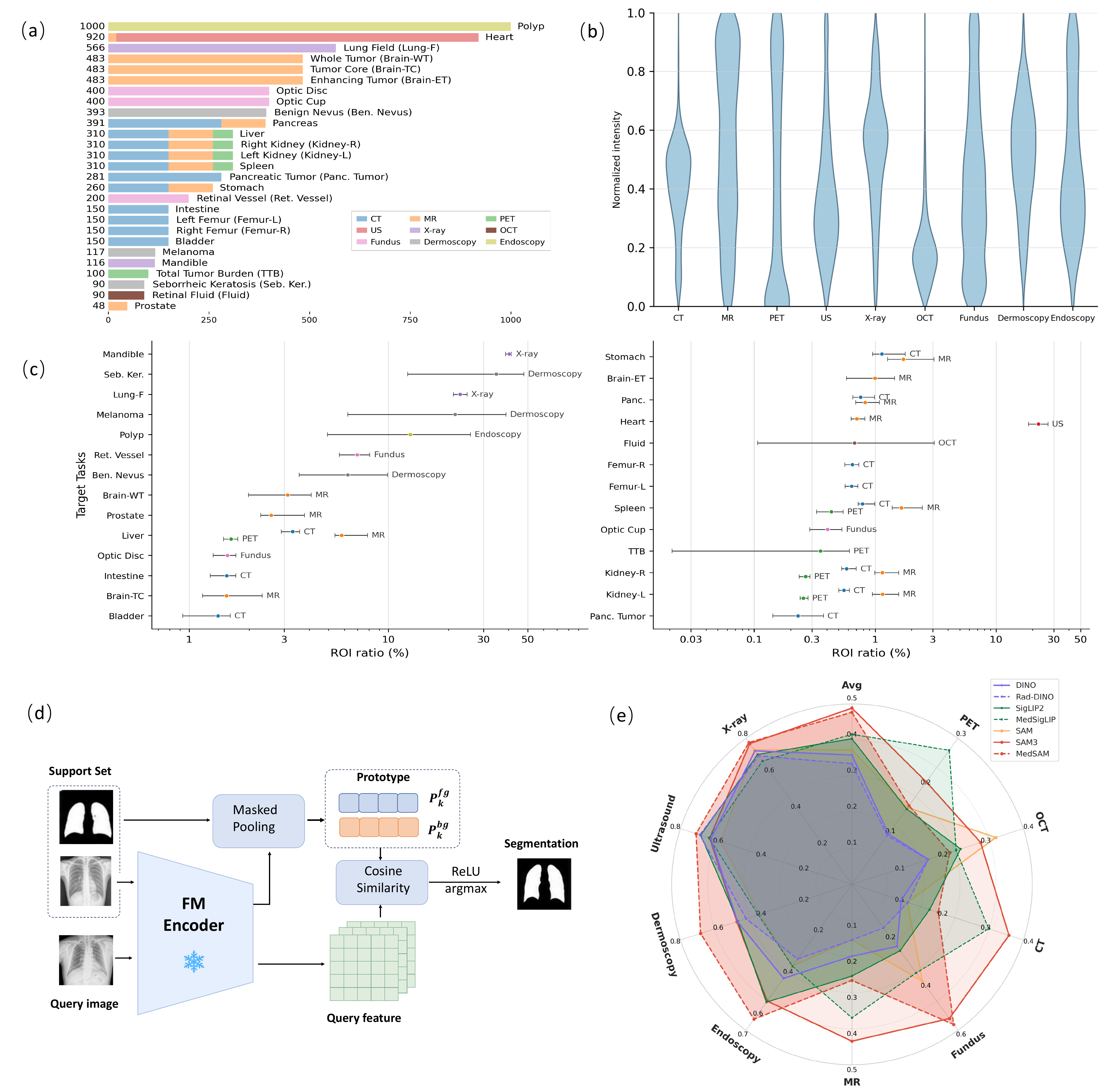} 
    \caption{
    Overview of the MICS benchmark.
    (a) Number of subjects across segmentation targets. (b) Normalized intensity distributions across nine medical imaging modalities. (c) ROI ratio distributions of segmentation targets across the MICS benchmark.
    (d) Unified foundation-model-based in-context segmentation pipeline.
    (e) Cross-modality comparison of representative foundation-model backbones.
    }
    \label{fig:mics_overview} 
\end{figure*}

\section{Related works}
\label{sec:related}

\subsection{In-context learning for medical image segmentation}
In-context learning (ICL) has emerged as a promising paradigm for solving novel tasks by conditioning models on a small set of support examples at inference time without parameter updates~\citep{fsl_survey}. In segmentation, this inference-time conditioning naturally corresponds to one-shot or few-shot segmentation~\citep{icl_examples_nips}, where one or a few annotated support image--mask pairs specify the target foreground for an unseen query image.
Early ICL-based segmentation methods used siamese architectures for one- or few-shot segmentation~\citep{roy2020squeeze,Vinyals2016}, 
but their  dataset-specific training limited the generalizability and robustness under domain shifts. 
Recent advances have leveraged self-supervised and large-scale pre-training to enhance ICL for medical image segmentation. For example, ALPNet~\citep{ouyang2022alpnet} constructs superpixel-based pseudo-tasks for annotation-free pre-training, enabling one-shot medical image segmentation on unseen modalities. Sli2Vol~\citep{sli2vol_miccai2021} and OneSeg~\citep{wu_one_seg2022} used
self-supervised slice-to-slice correspondense or registration for pre-training,
allowing 3D segmentation by propagating a single annotated slice across the volume. However, the pre-training dataset of these works have a limited diversity and scale, limiting their performance on unseen modality and structures. 

To better deal with unseen segmentation tasks, UniverSeg~\citep{butoi2023universeg} scales this direction to large-scale medical pre-training, allowing cross-site and cross-modality segmentation through in-context conditioning. Inspired by the segmentation foundation model SAM~\citep{sam_iccv2023}, MultiverSeg~\citep{wong2025multiverseg} uses multiple types of prompts (e.g., boxes and scribbles) as in-context guidance, and the context set is expanded with the currently segmented images to guide segmentation of the remaining images. However, these models are faced with high annotation cost due to the requirement of a large set of annotated images for supervised pre-training. To avoid this limitation, Matcher~\citep{liu2023matcher} showed that self-supervised foundation models such as DINOv2  also allows ICL based on dense matching between the support and query images. These works have showed the fisibility of using off-the-shelf foundation models for ICL-based segmentation, but the performance of different foundation models in  ICL-based segmentation on different types of medical images have not been comprehenstively investigated in the litearture. 

\subsection{Recent foundation models}
According to the pre-training paradigm, vision foundation models can be broadly categorized into three classes. The first class is based on self-supervised learning, such as the DINO family~\citep{dinov1,oquab2024dinov2, simeoni2025dinov3} that employes self-distillation to learn global representations from unannotated images, and Masked Auto-Encoder (MAE)~\citep{He9879206} that pre-trains a vision Transformer to reconstruct the image based on a small set of visbible patches. The second class is based on weak  supervision (i.e., text annotation in most cases), and trained by vision-language cross modality contrastive learning, such as CLIP~\citep{clip2021}, SigLIP~\citep{siglip2023}, BLIP~\citep{blip_icml2022}, and their medical versions like BioMedCLIP~\citep{biomedclip2025} and MedSigLIP~\citep{medsiglip_arxiv2025}. The third type of FMs use large-scale images with dense annotations for supervised segmentation, following a prompt-based segmentation framework for generalization to unseen objects, such as   SAM~\citep{sam_iccv2023}, SAM2~\citep{sam2_iclr2025}, and SAM3~\citep{sam3_iclr2026}. Following these works, some medical versions of SAM have been recently proposed, such as MedSAM~\citep{medsam_nc2024}, MedSAM2~\citep{MedSAM2_arxiv2025} and MedSAM3~\citep{liu2025medsam3}. These foundation models provide strong pre-trained vision encoders that can be adapted to different downstream tasks with high generalizability, yet their generalizability in terms of in-context learning for medical segmentation remains insufficiently studied.

\subsection{Recent benchmarks}
Benchmarks play an important role in systematically analyzing the performance of different models, which is critical for revealing the extent and limitations of current models and providing useful guidance for technological development. 
In medical image segmentation, there have been some task-specific benchmarks such as WORD~\citep{luo2022word} and A-Eval~\citep{Aeval_MIA2025} for analyzing the performance of traditional automatic segmentation models on abdominal organs. 
\cite{cvpr2025_Interactive_seg_ben} and \cite{huang2024samMIA} introduced large-scale medical image segmentation benchmarks to evaluate 
the performance of interactive medical segmentation, mainly limited to SAM-like models.  \cite{dinov3bench2025} invesitaged the performance of DINOv3 on both 2D and 3D medical image classification, segmentation and registration across diverse imaging modalities.

Several benchmarks have also been proposed for evaluating a broader range of foundation models. MedFMC~\citep{scidata2023fm_cls} and \cite{sun2025clipfairness} evaluated the performance and fairness of medical image classification of foundation models after fine-tuning. 
EHRshot~\citep{nips2023ehrshot} investigated few-shot performance  of foundation models on electronic health record classification tasks. For segmentation tasks, \cite{cbms2025_fm_tumor_seg_ben} compared fine-tuned foundation models for lung tumor segmentation, and  \cite{fu2026_oar} evaluated fundation models' performance on abdominal organ segmentation after fine-tuning. However, these works only considered a single or few modalities of medical images, and require task-specific fine-tunng in different downstream tasks. In contrast, this work provides a comprehensive benchmark for evaluating the training-free ICL ability of foundation models for medical image segmentation across multiple modalities.

% -----------------------------------------------------------------------------------------------------------------------------
\section{Method}
\label{sec:icl_benchmark}

MICS-Bench aims to evaluate the training-free ICL segmentation capabilities of foundation models across different medical imaging modalities. Unlike traditional supervised or fine-tuning-based pipelines, our benchmark aims to explore the inherent generalization ability of foundation models by keeping all vision encoders frozen for medical in-context segmentation.
For a fair comparison, we introduce a unified prototype-based dense matching framework for FM-based ICL segmentation, and evaluate 19 FMs with different paradigms and datasets for pre-training, as shown in Fig.~\ref{fig:mics_overview}. The evaluation spans 38 targets across 9 modalities. In addition to comparing the overall ICL segmentation performance of different FMs, we also investigate how their performance is sensitive to different and perturbed support images, which provides insights on robustness of using FMs for medical ICL segmentation.

\subsection{Unified in-context segmentation framework}
\label{sec:icl_framework}
Different foundation models often have different architectures. For example, the DINO family has only a pre-trained vision encoder, and the CLIP models have both a vision encoder and a textual encoder, while the SAM models have an extra prompt encoder and a mask decoder. To provide a unified and fair comparison, we focus on their shared part, i.e., the pre-trained  vision encoders in different FMs. To avoid introducing learnable parameters in ICL setting, we keep these vision encoders frozen and introduce a unified training-free framework based on prototype-matching 
for 1-way $K$-shot in-context segmentation, as shown in \Cref{fig:mics_overview}(d).

\subsubsection{Feature extraction of support and query images}
In the ICL segmentation setting, we use $I^Q$ to denote the query image and $\mathcal{S} = \big\{(I_k^S, Y^S_k)\big\}\quad(k= 1, 2, ..., K)$ to denote the set of support images, where $Y^S_k$ is the segmentation label for the $k$-th support image $I_k^S$, and $K=1$ corresponds to one-shot segmentation. Without loss of generalization, we follow existing one/few shot segmentation works~\citep{roy2020squeeze,liu2023matcher} to consider binary segmentation in the method formulation, which can be easily extended to multi-class segmentation by dealing with each class seperately.

\begin{table*}[!t]%[t]
\caption{Datasets and imaging modalities used in MICS benchmark.}
\label{tab:med_icl_bench_dataset}
\centering
\resizebox{0.7\width}{!}{
    \begin{tabular}{c|ccccc}
        \toprule
        Modality & Protocol & Dataset & Target & \ ROIs & Subject \\
        \midrule
        \multirow[c]{2}{*}{CT} & ceCT & MSD-Pancreas ~\citep{msd} & Pancreas (cancer) & 2 & 281 \\
           & non-ceCT & Word ~\citep{luo2022word} & Abdomen organs & 9 & 150 \\
        \midrule
        \multirow[c]{4}{*}{MR} & FLAIR, T1Gd, T2 & MSD-Brain ~\citep{msd} & Brain tumour & 3 & 483 \\
           & T2, ADC & MSD-Prostate ~\citep{msd} & Prostate & 1 & 48 \\
           & Cine & MSD-Cardiac ~\citep{msd} & Heart & 1 & 20 \\
           & Multi-seq & Flare 2022 ~\citep{FLARE22-LDH2024} & Abdomen organs & 6 & 110 \\
        \midrule
        \multirow[c]{2}{*}{X-Ray} & PA & Shenzhen ~\citep{xray_2014,xray_2022} & Lung & 1 & 566 \\
              & Panoramic & PandentalMSBench ~\citep{2024medsegbench} & Mandible & 1 & 116 \\
        \midrule
        \multirow[c]{2}{*}{Fundus} & Fundus & REFUGE ~\citep{refuge} & Optic cup and disk & 2 & 400 \\
               & Fundus & FIVES ~\citep{vessel_fives_2022} & Retinal vessel & 1 & 200 \\
        \midrule
        \multirow[c]{2}{*}{OCT} & SD-OCT & Duke DME ~\citep{duke_boe_2015} & Fluid & \multirow[c]{2}{*}{1} & 20 \\
    & SD-OCT & RETOUCH ~\citep{retouch_tmi2019} & Fluid (multiple) & & 70 \\
        \midrule
        Dermoscopy & Dermoscopy & ISIC 2017 ~\citep{isic2017} & Skin lesion & 3 & 600 \\
        \midrule
        Ultrasound & Echo & CAMUS ~\citep{camus2019} & Heart & 1 & 900 \\
        \midrule
        \multirow[c]{2}{*}{PET} & FDG PET & PSMA–FDG ~\citep{psma_fdg_petct_2025} & Prostate tumour & 1 & 100 \\
            & FDG, PSMA PET & Flare 2025 ~\citep{FLARE22-LDH2024} & Abdomen organs & 4 & 50 \\
        \midrule
        Endoscopy & Colonoscopy & Kvasir-SEG ~\citep{kvasir_seg} & Polyp & 1 & 1000 \\
        \bottomrule
    \end{tabular}
}
\end{table*}

For a given pre-trained vision  encoder $\phi$, we send the query and each of the support images to  $\phi$ to obtain their feature representations, respectively. Considering that all the foundation models in this work are based on vision Transformers, the raw output of  $\phi$ is a sequence of tokens that may include non-spatial tokens. To deal with segmentation tasks, we rearrange the token sequence into a feature map with the shape of $H\times W \times C$, where $H\times W$ is the token number, and $C$ is the dimension of features after removing the non-spatial tokens. Therefore, for an input image $I$, the corresponding feature map is obtained as:
\begin{equation}
F=\mathcal{R}\bigl(\phi(I)\bigr) %, \qquad t\in\{Q,S\},
\end{equation}
where $F\in\mathbb{R}^{H\times W\times C}$,  and $\mathcal{R}$ denotes the operation of removing non-spatial tokens and reshape. Accordingly, we use $F^Q$ and $F^S_k$ to  denote the feature maps of $I^Q$ and $I^S_k$, respectively.

\subsubsection{Prototype-based dense matching}
Given each support image $I^S_k$ and its binary foreground mask $Y^S_k$, we obtain a pair of foreground and background prototypes based on $F^S_k$, and measure the similarity of each element in the query image to each of the prototypes, leading to a foreground affinity map $A^{fg}_k$ and a background affinity $A^{bg}_k$ map, respectively. Specifically, let  $\hat{Y}^S_k$
denote foreground mask  down-sampled to the resolution of $F^S_k$, the foureground and background prototypes are:
\begin{equation}
\mathbf{p}^{fg}_k
=
\frac{
\sum_{i} F^S_k(i)\,\hat{Y}^{S}_k(i)
}{
\sum_{i}\hat{Y}^{S}_k(i)+\varepsilon
}; \quad
\mathbf{p}^{bg}_k
=
\frac{
\sum_{i} F^S_k(i)\big(1-\hat{Y}^{S}_k(i)
\big)}{
\sum_{i}\big(1-\hat{Y}^{S}_k(i)\big)+\varepsilon
},
\end{equation}
where $i$ denotes the spatial index of the feature map, and $\varepsilon = 1.0 \times10^{-5}$ is a small value for numeric stability. 

Then, let $A^{fg}_k(i)$ and $A^{bg}_k(i)$ denote the $i$-the element of the foureground and background affinity maps, respectively, and they are defined as:

\begin{equation}
A^{fg}_k(i)
=
\operatorname{ReLU}
\left(
sim(
F^Q(i),\mathbf{p}^{fg}_k)
\right),
\end{equation}
\begin{equation}
A^{bg}_k(i)
=
\operatorname{ReLU}
\left(
sim(
F^Q(i),\mathbf{p}^{bg}_k)
\right),
\end{equation}
where $sim(\cdot,\cdot)$ is the cosine similarity between two feature vectors, and ReLU is the Rectified Linear Unit function  that clips the similarity score to non-negative values,
retaining only positive feature alignment with the corresponding prototype.

Finally, the resulting affinity maps are upsampled to the resolution of $I^Q$, and then aggregated across the $K$ support images, leading to the aggregated affinity maps $\bar{A}^{fg}$ and $\bar{A}^{bg}$:
\begin{equation}
\bar{A}^{fg}
=
\frac{1}{K}
\sum_{k=1}^{K}\text{Up}(A^{fg}_k),
\qquad 
\bar{A}^{bg}
=
\frac{1}{K}
\sum_{k=1}^{K}\text{Up}(A^{bg}_k),
\end{equation}
where Up denotes up-sampling.
The final segmentation mask for $I^Q$ is obtained by assigning each pixel to the class with the higher similarity score, and its $i$-th element is:
\begin{equation}
Y(i)
=
\arg\max_{c\in\{\mathrm{fg},\mathrm{bg}\}}\bar{A}^c(i).
\end{equation}

\subsection{Foundation models for comparison}
We consider 19 foundation models for comparison and categorize them into three groups: general-purpose vision models, multimodal vision--language models, and medical-specific foundation models.

First, we included eight general purpose vision foundation models  with different pre-training paradigms, including two  models pretrained by supervised classification tasks ViT ~\citep{vit_iclr2021} and DeiT ~\citep{DeiT_icml2021}, three  self-supervised models DINO ~\citep{dinov1}, DINOv2 ~\citep{oquab2024dinov2}, and DINOv3 ~\citep{simeoni2025dinov3}, and three fully supervised promptable segmentation frameworks SAM~\citep{sam_iccv2023}, SAM2 ~\citep{sam2_iclr2025} and SAM3 ~\citep{sam3_iclr2026}.

Second, we included five vision-lanuage models pre-trained by cross-modality contrastive learning, and they are %\noindent\textit{Multimodal Vision and Language Models.} To investigate spatial discrimination and localization precision of vision–language models, we include 
CLIP~\citep{clip2021}, BLIP ~\citep{blip_icml2022}, BLIP2~\citep{blip2_icml2023}, SigLIP~\citep{siglip2023} and SigLIP2~\citep{siglip2_2025}. These models enable investigation of cross-modal grounding effects on vision encoders in medical image segmentation tasks.

Third, % \noindent\textit{Medical Specific Foundation Models.} 
to investigate the impact of medical domain-specific pre-training, we included six medical image foundation models, and they are: Rad-DINO~\citep{Raddino_nmi2025} that is pre-trained by self supervised learning, BiomedCLIP~\citep{biomedclip2025} and MedSigLIP~\citep{medsiglip_arxiv2025} that are pre-trained by vision-lanuage contrastive learning, and  MedSAM~\citep{medsam_nc2024}, MedSAM2~\citep{MedSAM2_arxiv2025} and MedSAM3~\citep{liu2025medsam3} that are pre-trained for promptable medical image segmentation. 

For a fair comparison between these models, we employ their pre-trained visual encoders in the unified framework in Sec.~\ref{sec:icl_framework} for in-context segmentation, so that each model can segment the unseen target given a support image. In addition, as SAM3 and MedSAM3~\citep{liu2025medsam3} support text-prompted segmentation for dealing with unseen classes in open-vocabulary  settings, we also evaluate the text-prompt segmentation performance of these two models, and investigate  whether in-context segmentation with foundation models can outperform the text-prompt segmentation models. 

\subsection{Multi-modal dataset curation and statistics}
\label{sec:dataset_construction}

To comprehensively investigate the performance of FMs on medical in-context segmentation, we curated 17 publicly available datasets covering 9 major medical imaging modalities: Computed Tomography (CT), Magentic Resonance Imaging (MRI), X-ray, ultrasound (US), fundus photography, Optical Coherence Tomography (OCT), dermoscopy, endoscopy, and Positron Emission Tomography (PET). These datasets span a diverse range of anatomical regions and abnormalities, including abdominal organs,  prostate, cardiac structures, chest radiographs, retinal lesions, skin lesions, gastrointestinal polyps, and  tumors in structural and functional imaging. Table~\ref{tab:med_icl_bench_dataset} summarizes the key characteristics of these datasets. MICS benchmark includes diverse segmentation targets across imaging modalities, with varying normalized image intensity distributions and ROI ratios, as shown in \Cref{fig:mics_overview}(a--c).

For data preprocessing, all the images were normalized to the intensity range of [0,1], where the CT images were clipped with a   Hounsfield Units range of $[-150,350]$, and the other modalities were normalized by the $[1,99]$ percentiles. All volumetric data were reoriented to RAS orientation. To allevaite the effect of noise, we retained only slices containing at least 100 foreground pixels, enabling meaningful in-context segmentation. 
%To curate the data, we standardize all images to a normalized $[0,1]$ intensity range. Modality-specific adjustments prior to normalization include: (1) clipping CT Hounsfield Units to $[-150,350]$; (2) applying $[1,99]$ percentile clipping to MRI and related modalities to mitigate outliers. 
The images were also  resized to match the input requirement of vison foundation models, and the single-channel images were converted into three-channel counterparts if necessary.   %then preprocessed following the required format of each vision backbone (e.g., resizing, channel ordering, and intensity scaling). 
All segmentation masks were standardized to binary labels for each class respectively, to ensure consistent representation across categories and file formats.

\section{Experimental results}
\subsection{Experimental settings and implementation details}

All experiments were conducted on a workstation equipped with an NVIDIA H200 GPU. The models were executed using PyTorch 2.8 with CUDA 12.8 on Ubuntu 22.04.  
For each dataset and target class, five annotated cases were randomly selected to form a support pool, while all remaining cases served as a fixed query set. For each $K$-shot setting ($K=1, 3, 5)$, we evaluated all combinations of $K$ cases from this pool and averaged performance across the combinations. For example, for one-shot segmentation, we used five support images respectively and reported the average results acorss the five supports. For multimodal MR images, we followed prior studies~\citep{miccai2025_mr_miss} to concatenate the modalities into multi-channel inputs, i.e.,  FLAIR, T1Gd, and T2w sequences were used for brain tumor segmentation, and T2w and ADC sequences were used for prostate segmentation.

\begin{figure*}[!t]
    \centering
    \includegraphics[width=\textwidth]{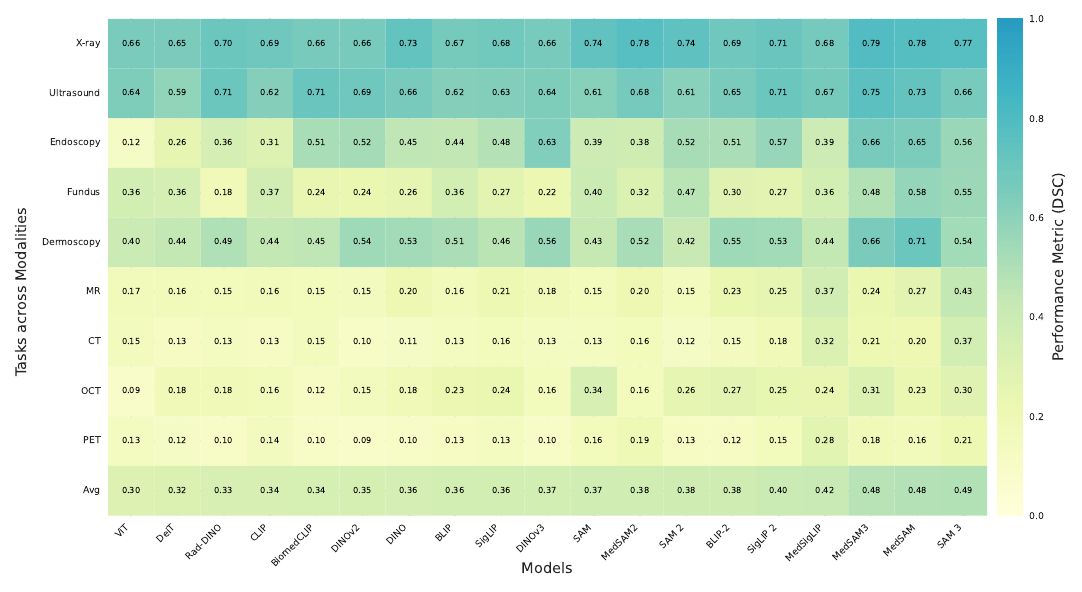}
    \caption{
         Overview of in-context segmentation performance in terms of Dice for foundation models under the one-shot setting, averaged over tasks within each medical modality. All metrics (Dice score) are averaged across five runs each with a different support image.
    }
    \label{perform_overall}
\end{figure*}

\begin{table*}[!t]
\caption{Quantitative benchmark results for 19 foundation models across tasks from nine medical imaging modalities in the one-shot setting. Dice and ASSD are averaged across five runs each  with a different support image. Best results are bolded, and second-best results are underlined.}
\label{tab:model_quantitative_results}
\centering
\renewcommand{\arraystretch}{0.85}
\setlength{\tabcolsep}{3.0pt}

\resizebox{\textwidth}{!}{%
\begin{tabular}{cl|ccccccccc|c||ccccccccc|c}
\toprule
\multirow{2}{*}{\textbf{Category}}
& \multirow{2}{*}{\textbf{Model}}
& \multicolumn{10}{c||}{\textbf{Dice (\%) $\uparrow$}}
& \multicolumn{10}{c}{\textbf{ASSD (pix) $\downarrow$}} \\
\cmidrule(lr){3-12}
\cmidrule(lr){13-22}

& & \textbf{PET} & \textbf{OCT} & \textbf{CT} & \textbf{MR}
& \textbf{Dermo.} & \textbf{Fundus} & \textbf{Endo.}
& \textbf{US} & \textbf{X-ray} & \textbf{Avg}
& \textbf{PET} & \textbf{OCT} & \textbf{CT} & \textbf{MR}
& \textbf{Dermo.} & \textbf{Fundus} & \textbf{Endo.}
& \textbf{US} & \textbf{X-ray} & \textbf{Avg} \\
\midrule

\multirow[c]{8}{*}{%
    \rotatebox[origin=c]{90}{\small General-Domain}%
}

& ViT
& 13.03 & 9.36 & 14.99 & 16.92 & 40.44 & 36.36 & 11.81 & 63.95 & 65.50 & 30.26
& 58.02 & 39.40 & 60.27 & 41.89 & 21.67 & 4.27 & 10.39 & 10.19 & 7.86 & 28.21 \\

& DeiT
& 11.79 & 17.71 & 12.74 & 16.22 & 43.66 & 35.64 & 25.92 & 58.84 & 65.43 & 32.00
& 64.14 & 20.68 & 69.36 & 47.02 & 20.53 & \textbf{3.44} & 18.24 & 9.98 & 7.40 & 28.98 \\

& DINOv2
& 9.32 & 14.91 & 10.10 & 14.79 & 54.39 & 23.80 & 52.47 & 69.32 & 65.79 & 34.99
& 84.34 & 30.09 & 72.46 & 53.84 & 17.97 & 11.61 & 11.90 & 8.67 & 8.42 & 33.26 \\

& DINO
& 10.35 & 17.85 & 11.49 & 19.92 & 53.43 & 25.55 & 45.11 & 65.74 & 73.16 & 35.84
& 63.34 & 23.05 & 65.24 & 44.90 & 17.90 & 7.65 & 11.90 & 9.91 & 6.35 & 27.80 \\

& DINOv3
& 10.04 & 15.79 & 12.89 & 18.17 & 56.15 & 21.99 & 63.21 & 64.23 & 66.26 & 36.52
& 64.13 & 25.02 & 62.65 & 47.29 & 16.42 & 7.57 & \textbf{7.10} & 10.87 & 8.46 & 27.72 \\

& SAM
& 15.78 & \textbf{33.58} & 12.94 & 15.38 & 42.99 & 39.97 & 39.21 & 61.25 & 73.81 & 37.21
& 65.00 & 18.24 & 69.01 & 54.09 & 21.46 & 9.62 & 15.42 & 12.04 & 6.45 & 30.15 \\

& SAM 2
& 12.89 & 25.76 & 12.09 & 15.16 & 42.04 & 47.26 & 52.27 & 60.78 & 74.48 & 38.08
& 73.53 & 28.04 & 70.03 & 53.63 & 22.53 & 8.53 & 13.70 & 12.33 & 6.65 & 32.11 \\

& SAM 3
& \underline{21.06} & 30.02 & \textbf{36.64} & \textbf{43.48}
& 53.70 & \underline{55.18} & 55.95 & 66.36 & 77.10 & \textbf{48.83}
& 62.41 & 21.34 & \textbf{40.06} & \textbf{29.23}
& 16.49 & 8.03 & 11.28 & 10.00 & 5.28 & \underline{22.68} \\
\midrule

\multirow[c]{5}{*}{%
    \rotatebox[origin=c]{90}{\small Multimodal}%
}
& CLIP
& 14.31 & 16.46 & 12.78 & 16.22 & 43.73 & 36.92 & 31.14 & 62.17 & 69.16 & 33.66
& \textbf{52.97} & 21.85 & 54.35 & 42.31 & 17.70 & 4.15 & 13.54 & 10.27 & 6.14 & 24.81 \\

& BLIP
& 12.88 & 22.55 & 12.93 & 16.10 & 51.13 & 36.03 & 44.49 & 61.86 & 66.94 & 36.10
& 76.68 & \underline{16.81} & 66.90 & 52.25 & 16.17 & 10.44 & 12.90 & 9.11 & 6.55 & 29.76 \\

& SigLIP
& 13.13 & 23.73 & 15.88 & 21.39 & 45.70 & 26.90 & 48.10 & 62.79 & 68.36 & 36.22
& 114.76 & 39.24 & 86.50 & 54.30 & 16.72 & 14.94 & 8.74 & 10.13 & \underline{4.91} & 38.92 \\

& BLIP-2
& 12.11 & 27.29 & 14.56 & 22.80 & 54.79 & 29.54 & 51.08 & 64.93 & 69.35 & 38.49
& 70.15 & 18.43 & 67.56 & 46.67 & 13.98 & 14.45 & 10.04 & 9.14 & 5.92 & 28.48 \\

& SigLIP 2
& 15.50 & 25.38 & 18.13 & 25.44 & 53.19 & 27.29 & 56.54 & 70.54 & 71.19 & 40.36
& 105.77 & 18.88 & 73.48 & 46.86 & 15.09 & 16.86 & 8.78 & 7.83 & 5.24 & 33.20 \\
\midrule

\multirow[c]{6}{*}{%
    \rotatebox[origin=c]{90}{\small Medical}%
}
& Rad-DINO
& 10.02 & 17.74 & 13.06 & 15.45 & 49.39 & 17.91 & 35.81 & 70.94 & 70.41 & 33.42
& 76.86 & 24.48 & 63.67 & 48.45 & 19.46 & 11.55 & 15.06 & 8.09 & 7.22 & 30.54 \\

& BiomedCLIP
& 9.80 & 12.47 & 14.86 & 15.36 & 44.58 & 24.28 & 51.42 & 71.34 & 66.39 & 34.50
& 66.32 & 37.94 & 59.57 & 52.71 & 21.63 & 17.28 & 10.66 & 7.63 & 7.73 & 31.28 \\

& MedSAM2
& 19.42 & 15.99 & 15.99 & 20.16 & 51.51 & 32.00 & 38.28 & 67.53 & 77.53 & 37.60
& 61.67 & 43.90 & 67.50 & 49.01 & 17.53 & 13.49 & 14.04 & 8.94 & \textbf{3.85} & 31.10 \\

& MedSigLIP
& \textbf{27.54} & 24.33 & \underline{31.92} & \underline{37.00}
& 43.70 & 36.43 & 39.30 & 66.63 & 67.55 & 41.60
& \underline{53.42} & \textbf{8.94} & \underline{49.64} & \underline{31.29}
& 15.43 & 6.62 & \underline{7.49} & 8.64 & 5.26 & \textbf{20.75} \\

& MedSAM3
& 17.74 & \underline{31.49} & 20.89 & 23.66 & \underline{65.58} & 48.45 & \textbf{66.05} & \textbf{75.31} & \textbf{79.12} & 47.59
& 59.59 & 18.42 & 50.58 & 42.59 & \underline{12.93} & 7.96 & 10.97 & \underline{6.33} & 5.05 & 23.82 \\

& MedSAM
& 16.18 & 22.82 & 20.13 & 26.63 & \textbf{70.59} & \textbf{57.61}
& \underline{64.70} & \underline{72.69} & \underline{77.74} & \underline{47.68}
& 66.69 & 38.86 & 60.22 & 43.44 & \textbf{10.11} & \underline{3.49}
& 9.01 & \textbf{5.92} & 5.35 & 27.01 \\

\bottomrule
\end{tabular}%
}
\end{table*}

Following common practice in medical image segmentation, we used Dice similarity coefficient and Average Symmetric Surface Distance (ASSD) to measure the overall spatial overlap and boundary distance between the segmentation output and ground truth, respectively. Let $Y$ and $G$ denote the segmented mask and ground truth mask respectively, and let $\mathcal{Y}$ and $\mathcal{G}$ denote the set of points on the surface of the segmentation and ground truth, respectively, the two metrics are defined as:  
\begin{equation}
{Dice}(Y, G) = \frac{2\cdot|Y \cap G|}{|Y| + |G| + \varepsilon},
\end{equation}

\begin{equation}
{ASSD}(\mathcal{Y}, \mathcal{G}) = \frac{1}{|\mathcal{Y}| + |\mathcal{G}|} \left( \sum_{x \in  \mathcal{Y}} d(x, \mathcal{G}) + \sum_{x \in \mathcal{G}} d(x, \mathcal{Y})\right).
\end{equation}
where $d(x, \mathcal{G})$ is the distance between a point $x$ to the closest point in $\mathcal{G}$. Note that for volumetric images, we used slice by slice  segmentation, and reconstructed the results into 3D volumes for quantitative evaluation.

\begin{figure*}[!t]
    \centering
    \includegraphics[width=1\linewidth]{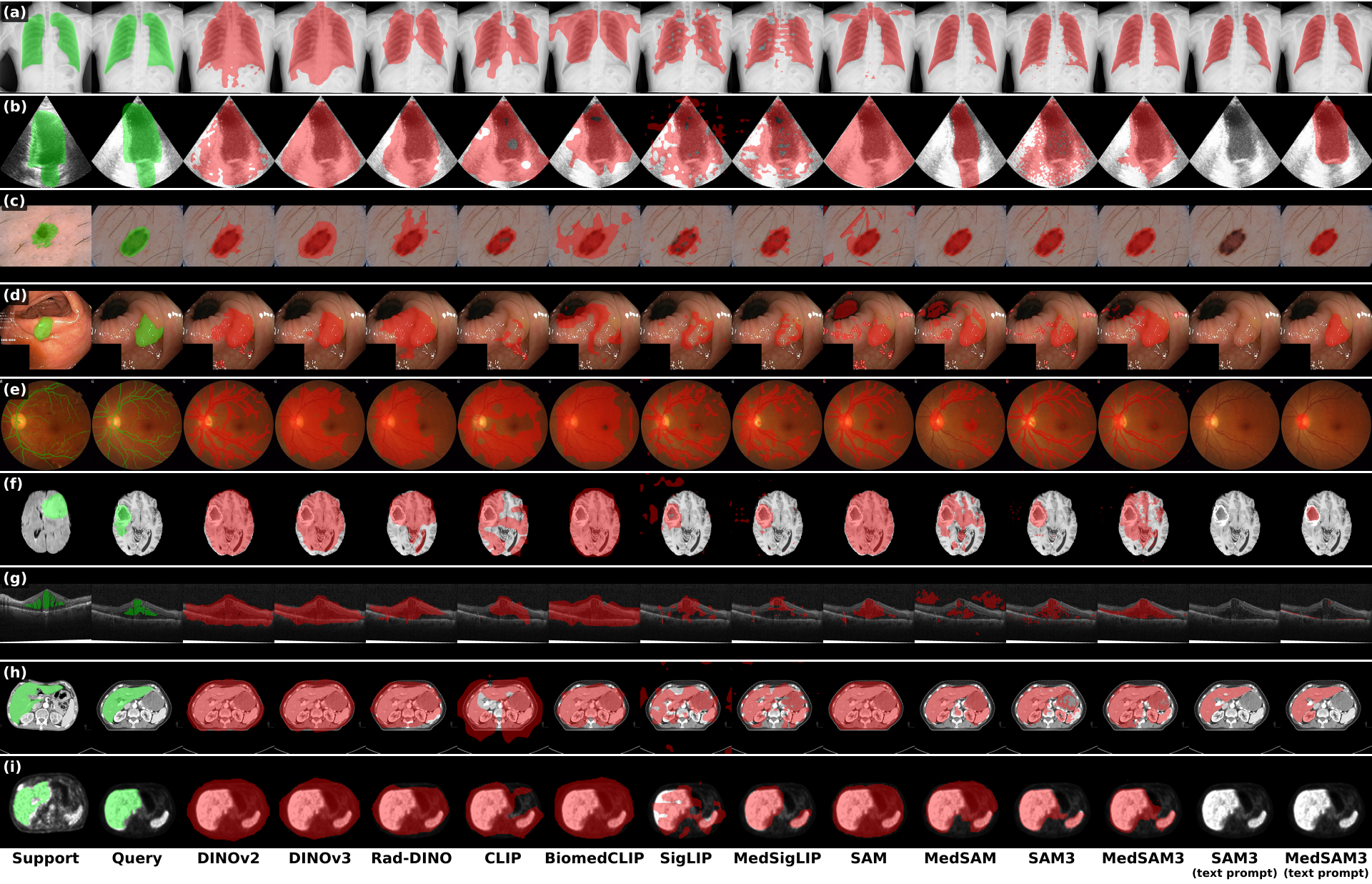}
    \caption{Visualization of segmentation targets across nine medical imaging modalities using representative foundation models. (a) X-ray, (b) Ultrasound, (c) Dermoscopy, (d) Endoscopy, (e) Fundus, (f) MR, (g) OCT, (h) CT, and (i) PET. Green overlays indicate ground-truth segmentation masks in the support and query images, while red overlays represent predicted segmentation masks. Dice scores are reported for each foundation model.}
    \label{fig:vis_all_seg}
\end{figure*}

\begin{figure*}[!t]
    \centering
    \includegraphics[width=1\linewidth]{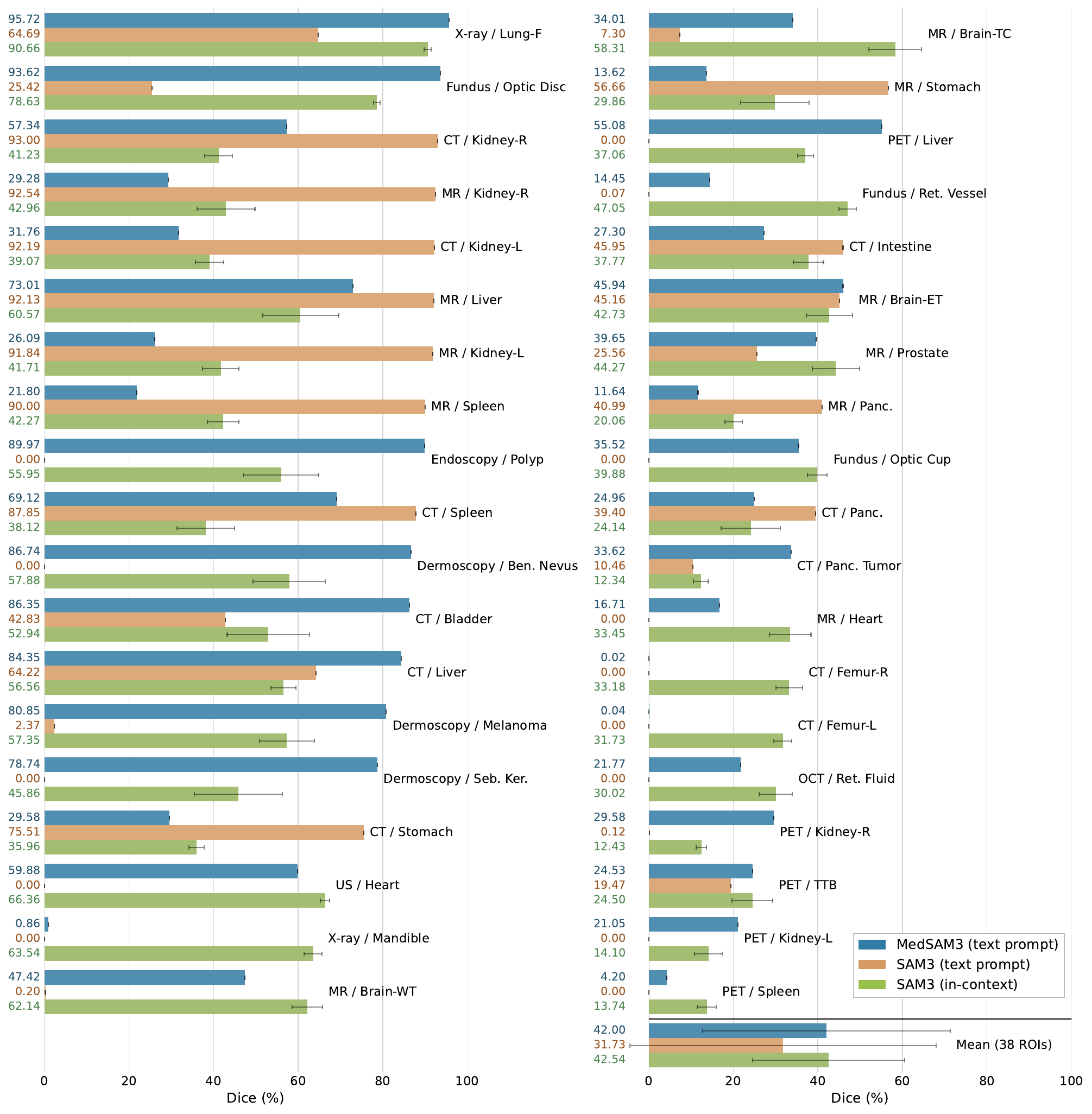}
    \caption{Comparison of in-context segmentation ability of SAM3 with text-prompted SAM3 and MedSAM3. Error bars indicate cross-task stadard deviation in the last group of the right column, and cross-sample standard deviation in the other groups. Abbreviations: Lung-F, Lung Field; Ret. Vessel, Retinal Vessel; Ben., Benign Lesion; Seb. Ker., Seborrheic Keratosis; Panc., Pancreas; TTB, Total Tumor Burden; WT, Whole Tumor; TC, Tumor Core; ET, Enhancing Tumor.}
    \label{fig:sam3_all}
\end{figure*}

\subsection{Overall one-shot performance across modalities}

We first measured the one-shot segmentation performance of the foundation models, and an overview of their Dice and ASSD values across the 9 modalities is shown in \Cref{tab:model_quantitative_results}, with the Dice scores visualized in \Cref{perform_overall}, %\Cref{perform_overall}, 
where the Dice values of different classes in the same modality are averaged. In addition, a radar plot showing the Dice values of representative models is presented in Fig.1~\ref{fig:mics_overview}(e). 

\Cref{perform_overall} shows that the foundation models have a large performance variance on different modalities. Genrally, their performance on the X-ray, Ultrasound and endocopic images are higher than those on the others, while  PET, OCT and CT images are the three modalities with the lowest performance.  Among the compared models, SAM3 obtained the highest average Dice of 48.83\%, followed by MedSAM with an average Dice of 47.68\%.  Note that the DINO families obtained relatively low performance in terms of Dice, such as 35.84\%, 34.99\% and 36.52\% achieved by DINO, DINOv2 and DINOv3, respectively. Interestingly, we found that the  two classification task-based fully supervised models (DeiT and ViT) performed slightly below these self-supervised models, with an average Dice of 32.00\% and 30.26\% respectively. In contrast, the vision-language models showed relatively mixed performance compared with the self-supervised models, with CLIP, BLIP and SigLIP2 obtaining an average Dice of 33.66\%, 36.10\% and 40.36\%, respectively.

Furthermore, as shown in Table~\ref{tab:model_quantitative_results}, the SAM family  achieved relatively high performance, with SAM, SAM2 and SAM3 obtaining an average Dice of 37.21\%, 38.08\% and 48.83\% respectively. However, model performance varies substantially across modalities. For example, MedSAM3 achieves an average Dice score of 79.12\% on X-ray images but only 17.74\% on PET images. MedSAM achieves the highest Dice scores on dermoscopy and fundus images, while MedSAM3 leads on endoscopy, ultrasound and X-ray, MedSigLIP on PET, SAM on OCT and SAM3 on CT and MRI. As also illustrated in Fig.~\ref{fig:mics_overview}(e), SAM3 has an overall higher balance between the different modalities than the other compared models, but it is inferior to MedSAM on dermoscopy and MedSigLIP on PET. These results indicate that there is no single foundation model that can outperform the others on all the medical image segmentation tasks, and the FMs that achieve high performance on most of these modaliteis may still fail on the other modalities, suggesting that the generalizability of FMs in medical in-context segmentation is still limited.

\Cref{fig:vis_all_seg} presents qualitative segmentation results across nine imaging modalities. Overall, the models differ substantially in foreground localization, boundary accuracy, and false-positive suppression. Most of the models have a relatively good performance on the skin lesion segmentation where the foreground has a good contrast to the background, while their performance on the other modalities is much lower. 
It can be observed that DINO and CLIP families generally have poor performance with many false positives, especially in lung segmentation from chest X-ray, ventricle segmentation from ultrasound, retinal vessel segmentation and abdorminal CT segmentation. In contrast, MedSAM and SAM3 achieved better performance than the other models in most modalities. The two models had a similar performance on the lung X-ray segmentation and skin lesion segmentation tasks. MedSAM3 obtained the best performance in the ventricle ultrasound segmentation task, while SAM3 outperformed MedSAM3 in the other segmentation tasks, such as brain tumour from MRI, liver from abdorminal CT and PET, OCT image segmentation tasks. Genreally, SAM3 had the best performance in most cases, though it may still fail on some modalities such as the ultrasound.  

\begin{figure*}[!t]
    \centering
    \includegraphics[width=\textwidth]{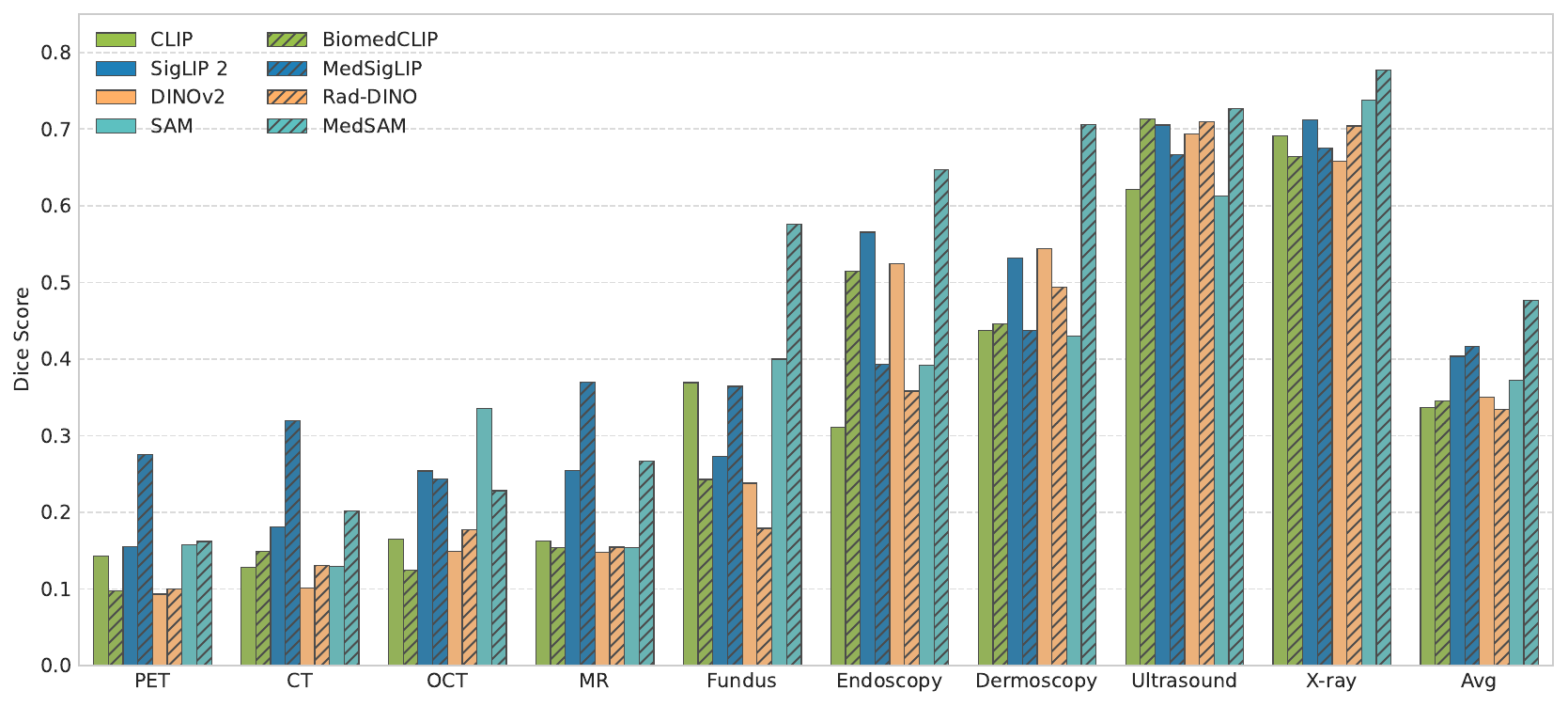}
    \caption{Performance comparison of representative general-domain and medical-specific foundation models across nine medical imaging modalities. Bars report the mean Dice score over tasks within each modality, and Avg denotes the average across all modalities.
    }
    \label{perform_specific}
\end{figure*}

\subsection{Comparison with text-prompt segmentation models}

Given the relatively high in-context segmentation performance of SAM3~\citep{sam3_iclr2026} in the different modalities shown in Table~\ref{tab:model_quantitative_results}, we further compare its in-text segmentation with text-prompt  segmentation, where the latter uses a target class name (i.e., \textit{the liver}) as the text prompt for segmentation, without using the annotated support image. As SAM3 was trained with natural images with limited generalization to concepts in medical image domains, we also included MedSAM3~\citep{liu2025medsam3} for comparison, which follows the text-prompt segmentation paradigm of SAM3 with enhanced ability to deal with medical concepts. Note that SAM3 (in-context) only requires one support image for each task in this experiment, and only uses the pre-trained visual encoder for inference. In contrast, the other two variants, SAM3 (text-prompt) and MedSAM3 (text-prompt) use their pre-trained image encoder, text encoder and mask decoder for inference.

\Cref{fig:sam3_all} shows a quantitative comparision of these three variants on the 38 segmentation tasks from the nine modalities. It can be observed that though MedSAM3 (text-prompt) outperforms the other two in 14 out of the 38 tasks, it is inferior to SAM3 (text-prompt) and SAM3 (in-context) in most tasks. For example, MedSAM3 (text-prompt) obtained a Dice score close to zero in segmentation of Mandible from X-ray, and femurs from CT, showing its limited generalizability to some unseen classes.   
SAM3 (text-prompt) achieved the best performance in 12 tasks, but also obtained the worst performance in 24 tasks, and failed to segment the target with an average Dice score $<1.0\%$ in 16 tasks. In contrast,  SAM3 (in-context) obtained the best performance in 12 tasks as well, and it outperformed SAM3 (text-prompt) and  MedSAM3 (text-prompt) in 24 and 20 tasks, respectively. Taking all the tasks together, SAM3 (in-context) obtained an average Dice of 42.54\%, which is much higher than 31.73\% obtained by SAM3 (text-prompt), and also better than 42.00\% obtained by  MedSAM3 (text-prompt).  Despite the close average performance between MedSAM3 (text-prompt) and SAM3 (in-context), the latter has less medical domain  knowledge during pre-training, and obtains a higher robustness across the 38 tasks, as suggested by the lower cross-task variance in Fig.~\ref{fig:sam3_all}. The reuslts domonstrate the supriority of in-context segmentation with a single support image over the state-of-the-art text-prompt segmentation models in dealing with unseen classes.

\subsection{Comparison between general-domain and medical-specific models}

To understand how medical-specific FMs help medical image in-contex segmentation compared with their general-domain counterparts, we compared four pairs of FMs in different families: 1) CLIP and BiomedCLIP; 2) SigLIP 2 and MedSigLIP; 3) DINOv2 and Rad-DINO; 4) SAM and MedSAM. In each pair, the two methods share the same pre-training paradigm, and the former is trained with general images, while the latter is trained with medical images. A quantitative comparison between these models is shown in 
\Cref{perform_specific}, where the average Dice scores in different modality are reported.

\begin{table*}[!t]
\caption{Stability analysis of foundation models for train-free medical in-context segmentation under perturbed support images. The std values are reported for stadard variation of the average Dice or ASSD under six spatial or intensity augmentations. 
The best results are bolded, and the second-best results are underlined. }
\label{tab:stability_analysis}
\centering
\resizebox{\textwidth}{!}{%
\begin{tabular}{cl|c|cccccc|c||c|cccccc|c}
\toprule
\multirow{3}{*}{\textbf{Category}}
& \multirow{3}{*}{\textbf{Model}}
& \multicolumn{8}{c||}{\textbf{Dice (\%) $\uparrow$}}
& \multicolumn{8}{c}{\textbf{ASSD (pix) $\downarrow$}} \\
\cmidrule(lr){3-10}
\cmidrule(lr){11-18}
& 
& Origin & Scale$\downarrow$ & Scale$\uparrow$ & Trans.
& $\gamma=0.7$ & $\gamma=1.5$ & Blur
& Mean$\pm$std
& Origin &  Scale$\downarrow$ & Scale$\uparrow$ & Trans.
& $\gamma=0.7$ & $\gamma=1.5$ & Blur
& Mean$\pm$std \\
\midrule

\multirow{8}{*}{\rotatebox{90}{General-Domain}}
& ViT & 30.26 
& 30.03 & 31.11 & 30.81 & 30.21 & 31.25 & 29.64 & 30.51$\pm$0.59
& 28.21 & 28.55 & 27.87 & 27.25 & 27.03 & 27.70 & 27.90 & 27.72$\pm$0.49 \\

& DeiT & 32.00
& 31.42 & 33.40 & 32.11 & 31.94 & 32.11 & 31.38 & 32.06$\pm$0.67
& 28.98
& 31.11 & 29.97 & 30.29 & 27.98 & 29.77 & 29.60 & 29.79$\pm$0.94 \\

& DINOv2 & 34.99
& 32.79 & 36.95 & 34.36 & 35.08 & 34.77 & 34.93 & 34.81$\pm$1.22
& 33.26
& 35.13 & 31.42 & 33.79 & 32.66 & 33.93 & 33.19 & 33.35$\pm$1.15 \\

& DINO & 35.84
& 33.32 & 37.87 & 35.15 & 36.20 & 35.69 & 34.98 & 35.53$\pm$1.37
& 27.80
& 29.75 & 27.38 & 28.91
& 27.08 & 27.95 & 28.26 & 28.22$\pm$0.90 \\

& DINOv3 & 36.52
& 33.50 & 38.88 & 35.14 & 36.05 & 36.43 & 36.48 & 36.08$\pm$1.62
& 27.72
& 30.34 & 26.88 & 29.07 & 27.51 & 28.19 & 27.58 & 28.26$\pm$1.15 \\

& SAM & 37.21
& 36.45 & 37.63 & 36.57 & 36.99 & 37.32 & 36.95 & 36.99$\pm$\underline{0.41}
& 30.15
& 30.74 & 30.09 & 30.38 & 30.20 & 30.12 & 30.32 & 30.30$\pm$\underline{0.22} \\

& SAM 2 & 38.08
& 36.69 & 38.82 & 37.53 & 37.51 & 38.33 & 38.50 & 37.90$\pm$0.72
& 32.11
& 32.75 & 31.51 & 32.00 & 32.40 & 31.63 & 31.38 & 31.95$\pm$0.49 \\

& SAM 3 & \textbf{48.83}
& \textbf{48.50} & \textbf{49.40} & \textbf{48.67}
& \textbf{48.97} & \textbf{48.75} & \textbf{49.35} & \textbf{48.94}$\pm$\textbf{0.34}
& \underline{22.68}
& \underline{22.48} & \underline{22.67} & \underline{22.48} & \underline{22.80} & \underline{22.41} & \underline{22.30} & \underline{22.52}$\pm$\textbf{0.17} \\

\midrule

\multirow{5}{*}{\rotatebox{90}{Multimodal}}
& CLIP & 33.66
& 33.15 & 34.45 & 33.22 & 33.70 & 33.42 & 32.83 & 33.46$\pm$0.51
& 24.81
& 24.76 & 25.89 & 25.14 & 24.34 & 25.07 & 24.07 & 24.88$\pm$0.59 \\

& BLIP & 36.10
& 35.54 & 36.70 & 35.36 & 35.93 & 36.31 & 35.27 & 35.85$\pm$0.52
& 29.76
& 29.73 & 29.87 & 30.85 & 30.06 & 29.56 & 30.93 & 30.16$\pm$0.53 \\

& SigLIP & 36.22
& 35.27 & 35.76 & 35.03 & 36.05 & 36.33 & 35.51 & 35.66$\pm$0.44
& 38.92
& 38.33 & 39.22 & 38.67 & 39.65 & 37.65 & 38.98 & 38.75$\pm$0.64 \\

& BLIP-2 & 38.49
& 38.02 & 38.82 & 37.38 & 38.46 & 38.42 & 39.01 & 38.35$\pm$0.54
& 28.48
& 27.90 & 29.61 & 28.38 & 29.10 & 28.49 & 27.17 & 28.44$\pm$0.79 \\

& SigLIP 2 & 40.36
& 39.87 & 39.57 & 38.92 & 40.14 & 40.28 & 40.04 & 39.80$\pm$0.45
& 33.20
& 32.90 & 34.87 & 34.73 & 35.01 & 33.19 & 33.54 & 34.04$\pm$0.85 \\

\midrule

\multirow{6}{*}{\rotatebox{90}{Medical}}
& Rad-DINO & 33.42
& 32.50 & 34.06 & 32.37 & 33.46 & 33.32 & 33.29 & 33.17$\pm$0.58
& 30.54
& 31.88 & 29.91 & 30.95 & 30.26 & 30.78 & 30.62 & 30.74$\pm$0.62 \\

& BiomedCLIP & 34.50
& 33.16 & 35.97 & 34.46 & 34.14 & 34.33 & 33.57 & 34.27$\pm$0.88
& 31.28
& 30.58 & 32.14 & 30.80 & 31.89 & 31.89 & 31.25 & 31.42$\pm$0.59 \\

& MedSAM2 & 37.60
& 37.88 & 38.05 & 36.60
& 36.54 & 38.06 & 37.66 & 37.46$\pm$0.65
& 31.10 
& 31.08 & 30.95 & 31.93
& 30.97 & 31.65 & 30.67 & 31.21$\pm$0.44 \\

& MedSigLIP & 41.60
& 40.10 & 42.21 & 41.03 & 41.39 & 41.09 & 41.05 & 41.15$\pm$0.62
& \textbf{20.75}
& \textbf{20.54} & \textbf{21.47} & \textbf{21.23} & \textbf{20.65} & \textbf{20.88} & \textbf{21.05} & \textbf{20.97}$\pm$0.32 \\

& MedSAM3
& 47.59 & 46.54 & \underline{48.26} & \underline{46.62} & 47.36 & \underline{47.58} & \underline{47.99} & \underline{47.39}$\pm$0.64
& 23.82 & 24.27 & 23.43 & 24.42 & 23.90 & 23.78 & 23.42 & 23.87$\pm$0.38 \\

& MedSAM &  \underline{47.68}
& \underline{46.89} & 48.02 & 46.29
& \underline{47.55} & 46.70 & 47.52 & 47.16$\pm$0.59
& 27.01
& 28.03 & 27.28 & 28.28
& 27.02 & 29.48 & 27.30 & 27.90$\pm$0.83 \\

\bottomrule
\end{tabular}%
}
\end{table*}

\begin{table}[!t]
\caption{Performance of different models with increased number of support images in in-context segmentation. The best results are bolded, and the second-best results are underlined. }
\label{tab:support_num_analysis}
\centering
\resizebox{0.48\textwidth}{!}{%
\begin{tabular}{cl|ccc|ccc}
\toprule
\multirow{2}{*}{\textbf{Category}}
& \multirow{2}{*}{\textbf{Model}}
& \multicolumn{3}{c|}{\textbf{Dice (\%) $\uparrow$}}
& \multicolumn{3}{c}{\textbf{ASSD (pix) $\downarrow$}} \\

& & 1-shot & 3-shot & 5-shot
& 1-shot & 3-shot & 5-shot
\\
\midrule

\multirow{8}{*}{\rotatebox{90}{General-Domain}}
& ViT
& 30.26 & 29.54 & 29.13
& 28.21 & 23.01 & 22.32\\

& DeiT
& 32.00 & 31.97 & 31.77
& 28.98 & 26.51 & 26.75\\

& DINOv2
& 34.99 & 36.32 & 36.25
& 33.26 & 32.73 & 32.82\\

& DINO
& 35.84 & 39.60 & 40.57
& 27.80 & 27.10 & 27.14\\

& DINOv3
& 36.52 & 36.89 & 37.30
& 27.72 & 24.61 & 24.40 \\

& SAM
& 37.21 & 39.55 & 40.06
& 30.15 & 29.24 & 29.00\\

& SAM 2
& 38.08 & 39.74 & 40.24
& 32.11 & 31.59 & 31.51\\

& SAM 3
& \textbf{48.83} & \textbf{50.54} & \textbf{50.90}
& \underline{22.68} & \underline{21.42} & \underline{21.26}\\

\midrule

\multirow{5}{*}{\rotatebox{90}{Multimodal}}
& CLIP
& 33.66 & 33.93 & 33.26
& 24.81 & 22.29 & 25.35\\

& BLIP
& 36.10 & 37.61 & 37.97
& 29.76 & 29.01 & 28.56\\

& SigLIP
& 36.22 & 37.36 & 37.62
& 38.92 & 38.44 & 38.79\\

& BLIP-2
& 38.49 & 40.69 & 40.99
& 28.48 & 32.57 & 33.46\\

& SigLIP 2
& 40.36 & 42.05 & 42.96
& 33.20 & 31.79 & 30.64\\

\midrule

\multirow{6}{*}{\rotatebox{90}{Medical}}
& Rad-DINO
& 33.42 & 34.83 & 35.14
& 30.54 & 29.75 & 29.63\\

& BiomedCLIP
& 34.50 & 35.65 & 35.85
& 31.28 & 27.48 & 26.44\\

& MedSAM2
& 37.60 & 39.28 & 39.67
& 31.10 & 29.60 & 29.25 \\

& MedSigLIP
& 41.60 & 42.86 & 42.67
& \textbf{20.75} & \textbf{19.32} & \textbf{19.30} \\

& MedSAM3
& 47.59 & 48.96 & 49.29
& 23.82 & 23.31 & 23.22 \\

& MedSAM
& \underline{47.68} & \underline{49.53} & \underline{49.99}
& 27.01 & 25.39 & 24.96\\

\bottomrule
\end{tabular}%
}
\end{table}

Overall, BiomedCLIP, MedSigLIP and MedSAM achieved higher average Dice scores than their respective general-domain counterparts. However, Rad-DINO is worse than DINOv2 in three common modalities (fundus, endoccopy and demoscopy), which is mainly due to that Rad-DINO is  pre-trained with radiographs only, showing its limited generalization to other modalities. In contrast, the pre-training datasets of BiomedCLIP, MedSigLIP and MedSAM have a higher diversity of modalities, leading to improved performance in the medical domain. Specifically, compared to SAM, MedSAM improved the average Dice from 37.21\% to 47.68\%, i.e, a gain of more than 10 percentage points.  Among the nine modalities, MedSAM outperformed SAM in eight modalities, and OCT is the only modality where SAM is obviously better than MedSAM. This is mainly due to that OCT is under-representated in the training set of MedSAM, and the results indicate that though foundation models trained on medical images generally outperform the general versions, they may have a lower generalizability on unseen medical domains. The phenomemon can also be found for BiomedCLIP and MedSigLIP. For example, fundus images is under-represented in the training set of BiomedCLIP~\citep{biomedclip2025}, which leads to a lower out-domain in-context generalization ability of BiomedCLIP than CLIP in fundus images.

% -----------------------------------------------------------------------------------------------------------------------------

\begin{figure*}[!t]
    \centering
    \includegraphics[width=\textwidth]{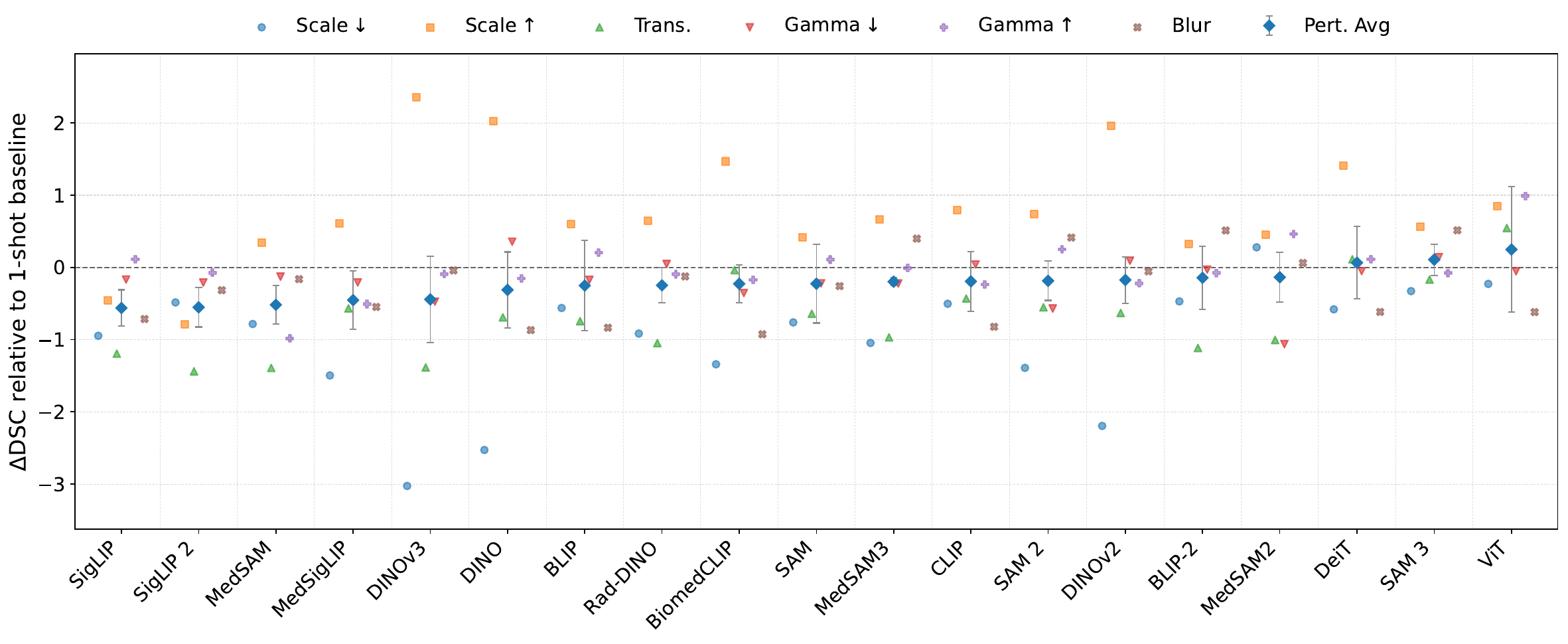}
    \caption{
    Performance variation of different models under support perturbations. The y-axis shows Dice (\%) difference from segmentation using the original support image. Models are ordered by the mean $\Delta$Dice across perturbation settings.
    }
    \label{fig:stability_analysis}
\end{figure*}

\subsection{Robustness against perturbations on support images}
In one-shot in-context segmentation learning, the segmentation performance may be sensitive to perturbations on the support image. To investigate how the foundation models are robust or sensitive to changes in the support image, we considered six types of perturbtaions under the same support image for each dataset: rescaling with a factor of 0.9 (scale$\downarrow$) or 1.1 (scale$\uparrow$), transformation by 10\% of the image size, Gamma correction with $\gamma=0.7$ or $\gamma=1.5$, and Gaussian blurring ($\sigma=1.0$). 

The corresponding results of different models shown in 
\Cref{tab:stability_analysis} demonstrate that for most of the models, the perturbed support led to a slight decrease of the segmentation Dice. Intrestingly, scale$\uparrow$ led to an improvement of average Dice for 17 out of the 19 models, while  scale$\downarrow$ caused a decrease of average Dice for 18 out of the 19 models. This is mainly because that most targets in medical images are relatively small, and a zoom-in for the support image helps obtaining more fine-grained feature representation of the target. With the perturbed support images, among the compared models, DINO had the largest  drop  of average Dice score (from 35.84\% to 35.53\%), while VIT achieved the largest increase of average Dice (from 30.26\% to 30.51\%). SAM3 also obtained an increased average Dice from 48.83\% and 48.94\%, with ASSD reduced from 22.68 pix to 22.52 pix. The low std values also show that SAM3 has a relatively higher robustness than the other models when the support image is perburbed. In contrast, DINOv3 is more sensitive to the perturbation with larger std values. For example, under the perturbation of  scale$\downarrow$, its average Dice dropped by around 3 percentage points, while that of SAM3 only decreased by 0.33 percentage points. A more illustrative presentation of these results is shown in  \Cref{fig:stability_analysis}, which demonstrates that SigLIP, MedSAM, MedSigLIP and DINOv3 generally have a decreased performance under the perturbations, while SAM3 and ViT benift from most of the perturbations, and SAM3 has a higher robustness than the other models. 

\subsection{Performance under few-shot setting }
As the user may provide multiple support images (i.e., few-shot) for in-context learning, we then investigate few-shot segmentation performance of the compared models by increasing the support image number from 1 to 3 and 5, and analyze how the models benifit from more support images.  The results are shown in \Cref{tab:support_num_analysis}. Among all the 
settings, SAM3 and MedSAM obtained the best and second-best average Dice, respectively. In terms of average ASSD, the top two models are   MedSigLIP and SAM3, respectively. Considering the large gap in terms of Dice and close ASSD values between MedSigLIP and SAM3, the latter has an overall  better performance under the different support sets. 
Generally, increasing the support set size improves performance for most models. Except for ViT and DeiT, all the other 17 models obtained improved Dice when the support image number increased from 1 to 3. Among these 17 models, 15 of them obtained a further improvement of Dice when five support images are provided, except for DINOv2 and CLIP. It can be observed that the improvement from 1-shot to 3-shot is larger than that from 3-shot to 5-shot. For example, for SAM3 and MedSAM, incrasing support image number from 1 to 3  led to average Dice gain of 1.71 and 1.85 percentage points, respectively. In contrast, further increasing the support image number to 5 only led to additional improvement of average Dice of 0.36 and 0.46 percentage points for the two models, respectively.

\section{Discussion}
Vision foundation models have recently been widely used in medical image analysis tasks due to their strong feature representation abilities and generalization to different tasks. However, for medical image segmentation tasks, these models usually need to be fine-tuned with an annotated dataset for automatic segmentation of specific classes. In spite of the large computational consumption and annotation cost for fine-tuning, the model fine-tuned for specific classes can hardly deal with other classes in automatic segmentation, limiting the generalizability. To deal this problem, in-context learning is critical as it does not require model parameter update and only needs one or few support images for segmentation of different unseen classes with high generalizability. Therefore, foundation models with strong in-context learning ability are highly desirable for medical image segmentation tasks. To boost development of in-context learnable foundation models for medical image segmentation, this work presents a timely and comprehensive benchmark that systematically evaluates the in-context segmentation ability of existing mainstream vision foundation models. The benchmark is important for  helping the community  better understand to what degree the existing foundation models support in-context segmentation, and reveals the promise and challenges in achieving this goal.

Our comprehensive evaluation of 19 foundation models on datasets from different medical imaging modalities shows that visual representations extracted from off-the-shelf pre-trained visual encoders indeed possess some in-context segmentation ability while still having a potential for improvement. Specifically, most models achieve relatively high in-context segmentation performance on X-ray, Ultrasound and Endoscopic images, while the results are still relatively poor on PET and OCT images, showing their large performance variation in different modalities. Generally, models in the SAM family outperformed those in the DINO and CLIP families, because the former's large-scale supervised training paradigm is better compatable with the downstream segmentation task. However, Table~\ref{tab:model_quantitative_results} shows that DINOv3 obtained a performance close to that of SAM and SAM2, indicating the feasibility of  in-context segmentation with self-supervised visual encoders, and it has the potential to avoid large-scale human annotations to train a generalizable model for in-context segmentation. The better performance of self-supervised models such as DINO and DINOv3  than  DeiT and ViT trained with fully supervised classification further provides evidence for this  potential. 

Our benchmark also shows that current medical foundation models can still hardly beat their general-domain counterparts in terms of generalization to  some unseen modalities for in-context segmentation. Comparison between the top models, i.e., SAM3 and MedSAM, shows that MedSAM performs better on 5 modalities, while falling behind SAM3 on the other four modalities. Further quantitative comparison between medical-specific foundation models and their general domain counterparts demonstrates that current medical image foundation models do not always outperform the general versions in all medical image modalities. The former may have a better performance on some modalities, but the pre-training with domain-specific images also leads to lower performance in some other domains or modalities, indicating that diversity of the pre-training dataset is essential for generalizable in-context segmentation cross different medical domains.

For in-context segmentation, robustness against support image variation is highly desirable. The results found that most models are senstive to perturbations in the support imgae, with a decreased performance when the support image is perturbed. However, SAM3 demonstrated a high robustness in this situation, and its performance even slightly improved under the perturbed support images. The instability of the other models helps to understand their weakness in practical use, and  some strategies for improved robustness may be considered in the pre-training stage. 

This work also has some limitations that could be addressed in future works. First, for a fair comparison of the different types of foundation models, we only considered their shared part (i.e., pre-trained visual encoder) and used a general prototype-based in-context segmentation framework. Some models may have specific designs for segmentation such as the mask decoder in SAM families, and some ad-hoc strategies for adapting these models for in-context segmentation may lead to better performance. However, our benchmark focuses on feature represetnation and transferability of the frozen encoders that are core of foundation models. Second, we only considered 2D visual encoders in the foundation models, as most general domain visual encoders  are designed for 2D images, and 3D image foundation models are relatively limited. For volumetric images such as CT and MRI, we used slice-by-slice segmentation to make the pipeline consistent across all datasets. In the future, with more 3D medical image foundation models developed, it is of interest to investigate the in-context segmentation performance of this special group of foundation models on volumetric medical images.

\section{Conclusion}

This study presents a comprehensive benchmark of 19 foundation models for training-free medical in-context segmentation across 38 anatomical targets in nine imaging modalities. Using a unified foreground-background prototype framework, we show that frozen visual encoders can segment diverse medical targets without parameter fine-tuning, but their performance needs to be improved on several medical image modalities. Fully supervised image segmentation foundation models demonstrated the highest in-context segmentation performance, but self-supervised learning models are also competitive with a potential to obtain comparable performance. Comparison between genral domain and medical domain foundation models, in addition to analysis on senstivity to support perturbations, further reveal some limitations of current medical image foundation models, which helps to guide future development of foundation models for generalizable in-context medical image segmentation. In the future, it is of interest to further benchmark foundation models pre-trained specifically for 3D volumes, and evaluate the performance of different in-context segmentation methods under the same set of pre-trained models.

\section{Acknowledgment}
This work was supported by the National Natural Science Foundation of China under Grant No. 62671118 and, in part, by the Natural Science Foundation of Sichuan Province under Grant No. 2025ZNSFSC0455.

\bibliographystyle{model2-names.bst}\biboptions{authoryear}
\bibliography{refs}

\end{document}